\documentclass[conference]{IEEEtran}
\IEEEoverridecommandlockouts

\usepackage{cite}
\usepackage{amsmath,amssymb,amsfonts}
\usepackage{algorithmic}
\usepackage{graphicx}
\usepackage{textcomp}
\usepackage{xcolor}
\def\BibTeX{{\rm B\kern-.05em{\sc i\kern-.025em b}\kern-.08em
    T\kern-.1667em\lower.7ex\hbox{E}\kern-.125emX}}

\begin{document}

\title{Value Locality in Specialized Vision Transformers}

\author{\IEEEauthorblockN{1\textsuperscript{st} Daniel Stopel}
\IEEEauthorblockA{\textit{The Institute of Electrical Engineering and Applied Physics} \\
\textit{The Hebrew University, Jerusalem, Israel}\\
daniel.stopel@mail.huji.ac.il}
\and
\IEEEauthorblockN{2\textsuperscript{nd} Freddy Gabbay}
\IEEEauthorblockA{\textit{The Institute of Electrical Engineering and Applied Physics} \\
\textit{The Hebrew University, Jerusalem, Israel}\\
freddy.gabbay@mail.huji.ac.il}
}

\maketitle
\begin{abstract}
Transformers have achieved remarkable success in computer vision, yet the Vision Transformer (ViT) architecture remains computationally and memory intensive due to the quadratic cost of self-attention and large intermediate activations. Many deployments apply ViTs to \textit{specialized tasks}, where full model generality is unnecessary. We analyze how general-purpose ViTs behave under such conditions and identify a key property: \textbf{strong value locality} in the attention block. This redundancy enables the construction of \textbf{Specialized Vision Transformers (S-ViTs)} through structural transformations—without retraining—paving the way for lightweight, training-free compression techniques that preserve accuracy while significantly improving efficiency.
\end{abstract}


\section{Introduction}
Transformers have revolutionized artificial intelligence, achieving remarkable success across domains such as natural language processing and computer vision. The Vision Transformer (ViT) architecture \cite{vit_1,deit,swin}, which applies self-attention to visual data, has a key alternative to convolutional neural networks (CNNs) \cite{VGG,ResNet} for large-scale vision tasks. However, ViTs impose substantial computational and memory costs due to the quadratic complexity of self-attention and the large size of intermediate activations \cite{10813351}, limiting their deployment in resource-constrained or real-time environments. While most ViTs are designed for general-purpose visual understanding, many real-world applications focus on \textit{specialized tasks} \cite{shen2017fastvideoclassificationadaptive, kang2017noscopeoptimizingneuralnetwork, pmlr-v139-kosaian21a}—such as industrial inspection, medical imaging, or autonomous navigation—where model generality is unnecessary. This distinction motivates the development of \textbf{Specialized Vision Transformers (S-ViTs)}, derived from general-purpose models through structural transformations rather than retraining. Such transformations offer a path to reduce computation, memory bandwidth, and storage footprint without sacrificing accuracy.

In this paper, we examine the behavior of general-purpose ViTs when applied to specialized visual domains. Understanding how ViTs adapt under such conditions is critical for identifying new opportunities for model compression and optimization. Our analysis explores whether \textit{value locality}~\cite{gabbay2021compression}—the tendency for similar or repeated values to appear in structured patterns—emerges within ViT internal representations, specifically in the activation outputs, the attention output, and across the attention block when operating on specialized tasks. Experimental results reveal strong locality patterns, indicating inherent redundancy that can be exploited for efficient, training-free compression. These findings establish a foundation for post-deployment optimization techniques that reduce computation and memory footprint while preserving model accuracy.
The remainder of this paper is organized as follows: Section \ref{sec:two} reviews related work, Section \ref{sec:three} details our analysis framework, Section \ref{sec:four} presents experimental results, and Section V concludes the paper.

\section{Related Studies} \label{sec:two}
Recent work has introduced compression techniques for general-purpose CNNs deployed on specialized tasks without requiring retraining. The \textit{Value-Locality-Based Compression (VELCRO)} algorithm~\cite{gabbay2021compression} demonstrated that activations in such CNNs often exhibit \textit{value locality}—a property whereby activation values remain similar across inferences within a narrow domain. VELCRO replaces these activations with constant averages, reducing computation with minimal accuracy degradation. Its successor, \textit{S-VELCRO}~\cite{gabbay2022structured}, extended this concept to structured filters, eliminating entire convolution kernels exhibiting high value locality. Both methods leverage a \textit{variance tensor} to identify candidate regions for constant substitution, enabling effective compression without retraining.

While prior works have focused primarily on CNN architectures, no previous studies have examined the behavior of general-purpose ViTs under specialized task conditions. This gap is significant, as the computational and memory demands introduced by ViT models are substantially higher than those of CNNs due to the quadratic complexity of self-attention and the large volume of intermediate activations. Understanding how ViTs behave when applied to specialized domains is therefore critical for identifying new opportunities for model compression and optimization. In this work, we aim to analyze these behavioral characteristics and explore whether principles such as value locality—previously observed in CNNs—also emerge in ViTs, potentially enabling efficient, training-free compression techniques tailored for specialized vision tasks.

\section{S-ViT Analysis Framework} \label{sec:three}
\begin{figure}[t]
    \centering
    \includegraphics[scale=0.3]{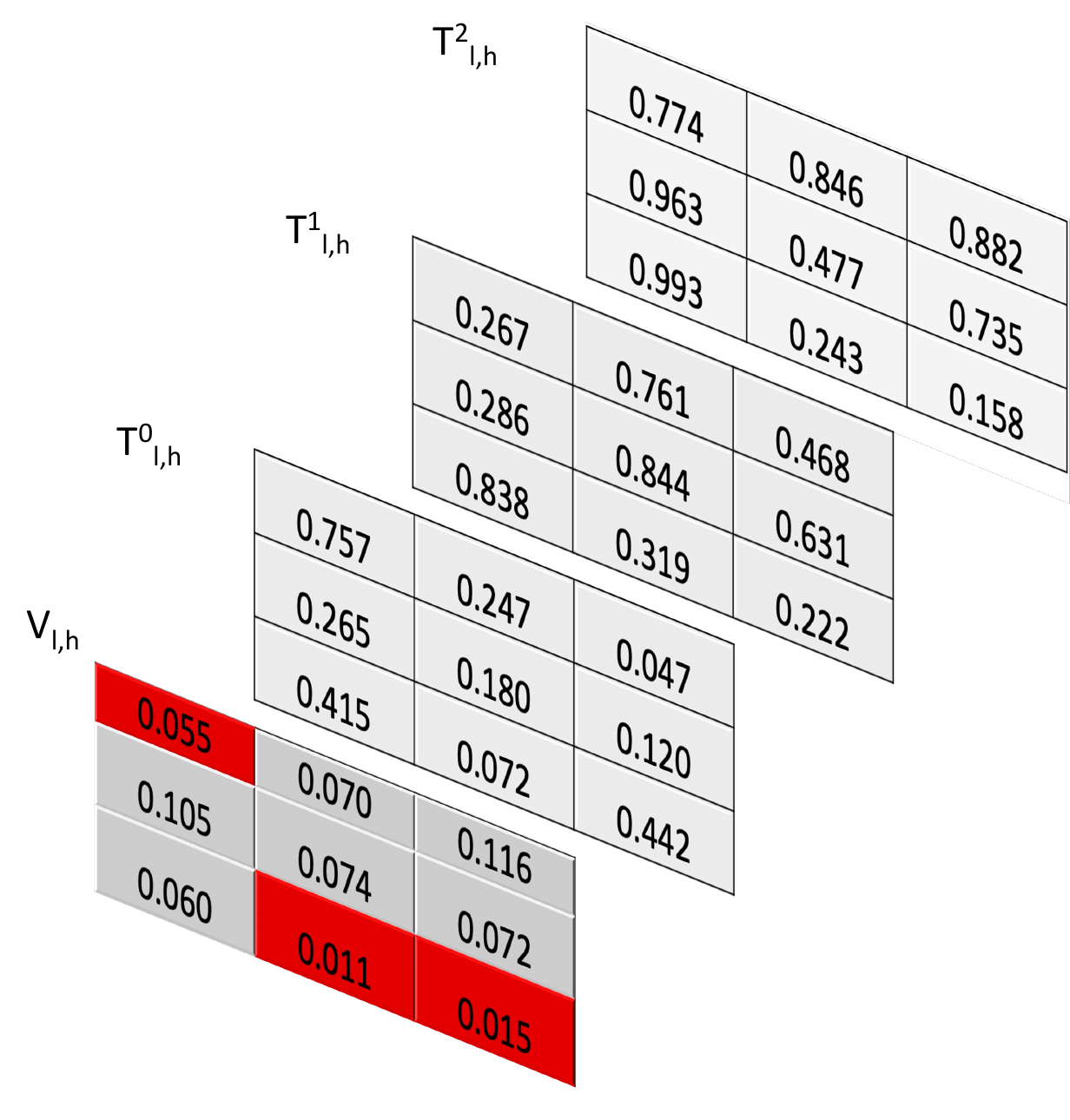}
    \caption{Illustration of value locality across specialized-domain inputs. Each $T^{(m)}_{l,h}$ represents the tensor slice at layer $l$ and head $h$ for sample $m$, and $V_{l,h}$ shows the corresponding variance tensor computed over all samples.}
    \label{fig:value_locality}
\end{figure}

The principle underlying the proposed analysis of S-ViTs is based on the property of \textit{value locality} \cite{gabbay2021compression, gabbay2022structured}. Similar to specialized CNNs, value locality suggests that when a ViT model operates on specialized tasks, the elements of its activation, query, key, and value matrices exhibit similar values across different input samples during inference. This behavior arises from the inherent similarity of the input images within a specialized domain, which often share common patterns, textures, or semantic structures. As a result, the intermediate representations in the attention mechanism and feed-forward layers tend to produce values that are locally correlated. Figure~\ref{fig:value_locality} illustrates this property by showing how elements of the activation and attention-related tensors remain in close numerical proximity across multiple input samples. 

To quantify the degree of value locality in Vision Transformers, we define a \textit{variance tensor} $V$, computed over the intermediate tensors of the model—specifically, the output layer, activation, query, key, and value matrices. Let $T[l][h][i][j]$ denote the element located at layer $l$, attention head $h$, and coordinates $(i,j)$ within one of these tensors. The variance of each element is measured across $N$ input samples belonging to a specialized classification task, and is defined as:
\begin{equation}
\begin{aligned}[t]
V_{l,h,i,j} &= \operatorname{Var}(T_{l,h,i,j}) \\
&= \mathbb{E}\!\left(T_{l,h,i,j}^2\right) - \mathbb{E}\!\left(T_{l,h,i,j}\right)^2 \\
&= \frac{1}{N}\sum_{m=0}^{N-1} \big(T^{(m)}_{l,h,i,j}\big)^2
   - \left(\frac{1}{N}\sum_{m=0}^{N-1} T^{(m)}_{l,h,i,j}\right)^2.
\end{aligned}
\end{equation}
A small value of $V_{l,h,i,j}$ indicates that the corresponding tensor element exhibits high value locality, suggesting redundancy that can be exploited for compression in S-ViT deployments.

\section{Experimental Analysis} \label{sec:four}
\begin{figure}[t]
    \centering
    \includegraphics[width=\columnwidth]{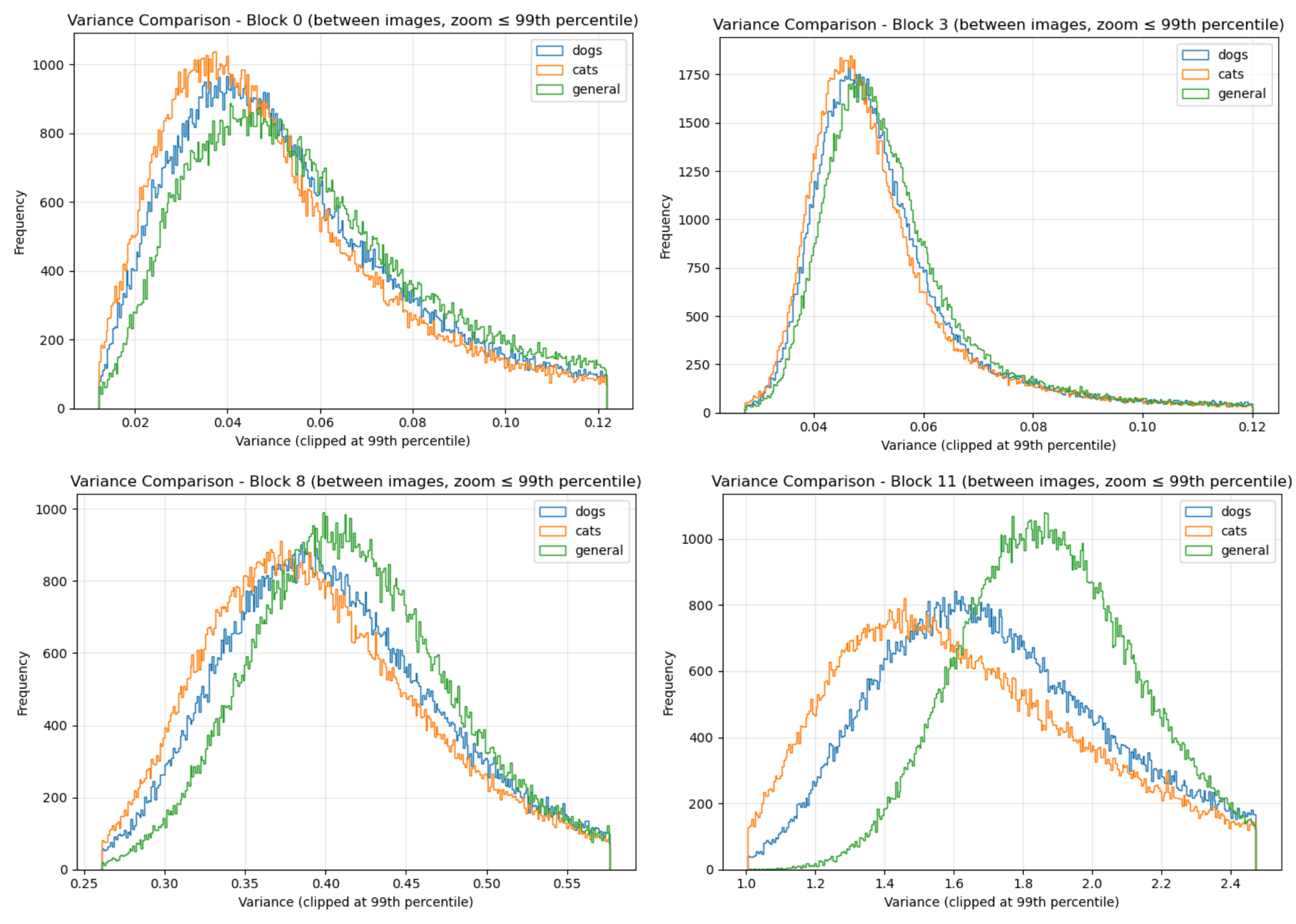}
    \caption{Distribution of variance values across four ViT blocks (0, 3, 8, and 11) for three input domains: specialized “dogs,” specialized “cats,” and a general-purpose dataset. For each block, the histogram shows the frequency of elementwise variance (clipped at the 99th percentile) computed across images within each domain.}
    \label{fig:var_tensor}
\end{figure}

Our experiments are conducted using PyTorch~\cite{10.5555/3454287.3455008} and the ILSVRC-2012 (ImageNet) dataset~\cite{5206848}. We evaluate a Vision Transformer (ViT) model quantized with PTQ4ViT~\cite{yuan2024ptq4vitposttrainingquantizationvision}. To study specialized behavior, we construct two domain-specific groups—\textit{Cats} and \textit{Dogs}—each containing 200 samples from ImageNet. A \textit{General} group is formed by randomly selecting samples from diverse classes. For every model layer, we compute the variance tensor of the activation, query, key, value, and layer-output tensors across all inputs within each group. This variance captures the elementwise variability across samples and serves as a measure of value locality: lower variance indicates higher similarity and thus greater redundancy in the tensor values. Figure~\ref{fig:var_tensor} shows the variance distributions (clipped at the 99th percentile) of the output activations for representative layers 0, 3, 8, and 11. Across all layers, the specialized groups exhibit noticeably tighter variance distributions than the general group, with the gap widening in deeper layers. Early layers show modest differences, but by layers 8 and 11 the \textit{Cats} and \textit{Dogs} groups demonstrate substantially lower variance and sharper peaks. Similar behavior is also observed for the query, key, and value matrices. These results indicate that ViTs operating on specialized tasks produce more predictable and localized tensor values, especially in deeper attention blocks. This strong value locality suggests significant opportunities for training-free compression and approximation methods to reduce computation and memory usage.

\section{Conclusion}
This work examined the behavior of general-purpose Vision Transformers when applied to specialized visual tasks. Through an analysis of the variance tensor across all intermediate representations, we showed that layer-output tensors exhibit strong value locality within specialized domains. This locality becomes more pronounced in deeper layers, indicating substantial redundancy that does not appear in general-purpose settings. These findings reveal that ViTs inherently simplify their internal representations under specialized inputs, creating an opportunity for efficient, training-free compression and approximation techniques. Future work will leverage these insights to develop lightweight algorithms and hardware-oriented optimizations that reduce computation and memory costs without retraining the model.

\bibliographystyle{IEEEtran}
\bibliography{article}
\end{document}